\documentclass[10pt]{article} 
\ifdefined\anonymous
  \usepackage{tmlr}            
\else
  \usepackage[preprint]{tmlr}  
\fi

\usepackage{amsmath,amsfonts,bm}

\def\eqref#1{equation~\ref{#1}}

\def\1{\bm{1}}

\DeclareMathAlphabet{\mathsfit}{\encodingdefault}{\sfdefault}{m}{sl}
\SetMathAlphabet{\mathsfit}{bold}{\encodingdefault}{\sfdefault}{bx}{n}

\usepackage{hyperref}
\usepackage{url}

\usepackage[utf8]{inputenc}
\usepackage{latexsym}
\usepackage{placeins}
\usepackage{multirow}
\usepackage{booktabs}
\usepackage{makecell}
\usepackage[svgnames]{xcolor}
\usepackage{colortbl}
\usepackage{graphicx}
\usepackage{amssymb}
\usepackage{microtype}
\usepackage[ruled,vlined,linesnumbered]{algorithm2e}
\usepackage{caption}
\usepackage{subcaption}
\definecolor{bestred}{RGB}{255,230,230}

\title{Difficulty-Aware Inference-Time Steering for Large Language Models}

\author{\name Yingya Li, Guergana Savova \\
      \addr Boston Children's Hospital and Harvard Medical School \\
      \addr \{firstname.lastname\}@childrens.harvard.edu}

\def\month{MM}  
\def\year{YYYY} 
\def\openreview{\url{https://openreview.net/forum?id=XXXX}} 

\ifdefined\anonymous\else
\fancypagestyle{firstpage}{%
  \fancyhf{}%
  \lhead{Preprint version}%
  \cfoot{\thepage}%
}
\fi

\begin{document}

\maketitle
\ifdefined\anonymous\else\thispagestyle{firstpage}\fi 

\begin{abstract}
Inference-time activation steering provides a lightweight way to control LLM behavior
without updating model parameters. Existing methods, however, do not explicitly
account for model-relative task difficulty when constructing steering
directions. We propose \underline{D}ifficulty-\underline{A}ware \underline{I}nference-\underline{T}ime \underline{S}teering
(DA-ITS), which uses in-context pointwise $\mathcal{V}$-usable
information (\textsc{pvi}) to identify difficult examples and construct
steering vectors from selected difficult example subsets. Across seven
general-domain, biomedical, and clinical tasks and a range of LLMs (7B--70B parameters), DA-ITS outperforms few-shot prompting and achieves
stronger average Macro-F1 scores than existing advanced steering approaches. The method remains
effective across a range of difficulty-selection fractions and shows
particularly strong gains on domain-specific tasks.
These results suggest model-relative difficulty is a useful signal
for targeted inference-time steering.
\end{abstract}

\section{Introduction}
\label{sec:introduction}

Large language models (LLMs) have shown strong performance across various tasks ranging from language
understanding and reasoning to generation
\citep{chang2024survey,naveed2025comprehensive}. However, reliably aligning
their behavior towards a desired target remains a fundamental challenge
\citep{ouyang2022training,bai2022training,liu-etal-2024-aligning,chang2024survey, naveed2025comprehensive}. Supervised fine-tuning and
preference optimization modify model parameters and therefore require large amounts of
labeled data and computational resources that can scale with model size
\citep{ouyang2022training,rafailov2023direct}. Although prompting leaves
model parameters unchanged, its effectiveness can be sensitive to prompt
format, demonstration selection and ordering, and context organization
\citep{zhao2021calibrate,lu-etal-2022-fantastically,sclar2024quantifying, liu-etal-2024-lost}.
These challenges are further amplified in specialized, high-stakes domains such
as biomedicine and healthcare, where inputs are often long and complex, labeled data are
scarce, and model adaptation can be computationally expensive
\citep{liu-etal-2024-lost,chen-hirschberg-2024-exploring,
gema-etal-2024-parameter,hager2024evaluation}.

In this context, representation engineering offers an alternative point on the spectrum
between parameter-level fine-tuning and in-context prompting by directly
intervening on internal model representations at inference time while
keeping model parameters unchanged
\citep{zou2023representation,liu-etal-2024-aligning}. A prominent approach within representation engineering is activation
steering, which modifies intermediate activations using directions
associated with target behavior
\citep{turner2024steering,rimsky-etal-2024-steering,
li2023inference,arditi2024refusal,zhang-etal-2024-truthx,
stolfo2025instruction,wang2025semantics}. Such interventions have shown
effectiveness in truthfulness, hallucination mitigation, refusal
behavior, instruction following, and general downstream reasoning
\citep[e.g.,][]{li2023inference,rimsky-etal-2024-steering,
zhang-etal-2024-truthx,arditi2024refusal,
stolfo2025instruction,wang2025semantics}. More broadly, steering has been argued to constitute a distinct model adaptation paradigm that enables targeted behavioral changes through interventions in activation space \citep{ostermann2026weights}.

Many activation-steering methods construct
steering directions by aggregating contrastive examples without
explicitly considering whether some examples are more informative than
others \citep{rimsky-etal-2024-steering,arditi2024refusal}. For example, Contrastive Activation Addition
(CAA) averages activation differences across contrastive examples to form
a single steering direction \citep{rimsky-etal-2024-steering}. More
recent methods have introduced adaptive interventions. For example, Semantics-Adaptive Dynamic Intervention (SADI) adjusts the
intervention according to the representation of the current input
\citep{wang2025semantics}. AdaSteer dynamically adjusts steering
strength based on input characteristics \citep{zhao-etal-2025-adasteer}. Methods such as dynamic steering with episodic memory condition steering on retrieved activation information and
generation context \citep{do-etal-2025-dynamic}.

Uniformly aggregating contrastive examples implicitly assumes that all
examples are equally informative, yet prior work shows that examples can
differ substantially in their contribution to learning and generalization
\citep{toneva2019iclr-empirical,swayamdipta-etal-2020-dataset,
paul2021deep}. Recent work further suggests that difficulty-related information is
reflected in LLM representations
\citep{lee2025probing,lugoloobi2025llms}. These findings motivate exploring model-relative difficulty as a criterion for identifying informative examples in steering-vector construction.

In this study, we propose \underline{D}ifficulty-\underline{A}ware \underline{I}nference-\underline{T}ime \underline{S}teering
(DA-ITS), a three-stage framework that uses model-dependent task
difficulty to guide steering-vector construction and inference-time steering. We hypothesize that
difficult examples provide more informative contrastive signals. For
easy examples, the correct-incorrect activation difference may largely
reflect distinctions the model already represents well, whereas difficult
examples may better expose decisions for which its current representations
are insufficient. This hypothesis is supported by recent evidence that
difficulty-related information is recoverable from LLM internal
representations \citep{lee2025probing,lugoloobi2025llms}. We measure
difficulty using in-context pointwise $\mathcal{V}$-usable information
(\textsc{pvi}), a model-relative measure of how much usable information
an input provides for predicting its label that avoids additional
fine-tuning \citep{ethayarajh2022understanding,lu-etal-2023-measuring}.
DA-ITS ranks examples by in-context \textsc{pvi}, constructs steering
vectors from selected difficult subsets, and applies them to internal
representations at inference time while keeping all model parameters
frozen.

Our contributions are as follows:

\begin{itemize}

\item We introduce DA-ITS, a training-free activation-steering
framework that uses model-relative difficulty, estimated with in-context
\textsc{pvi}, to guide example selection for steering-vector construction.

\item We conduct a broad evaluation across seven general-domain,
biomedical, and clinical tasks and LLM families and scales,
showing that DA-ITS consistently improves over few-shot prompting and is
competitive with or better than leading inference-time steering
methods.

\item We show that effective steering can be achieved using only a
subset of difficult examples, suggesting that difficulty-aware selection
can utilize useful steering information while reducing the number of examples needed for steering-vector construction.

\end{itemize}

\section{Related Work}

\subsection{Inference-time control and steering}
\label{sec:related:steering}

Inference-time control aims to modify model behavior during deployment
without updating the underlying model parameters. Existing approaches
operate at different levels, including prompting, attention-head
intervention, and direct manipulation of hidden representations. Among
representation-level methods, CAA
constructs fixed residual-stream directions by averaging activation
differences over contrastive examples
\citep{rimsky-etal-2024-steering}, while Inference-Time Intervention (ITI) identifies predictive attention heads and applies learned
intervention directions to selected heads \citep{li2023inference}.
More recent work has introduced adaptive controls. For example, \citet{wang2025semantics} modulates selected activation elements based
on the current input representation.
\citet{do-etal-2025-dynamic} and \citet{zhao-etal-2025-adasteer} use retrieval- or input-conditioned information to
adjust the intervention.
Together, these methods span fixed, localized, and input-adaptive forms
of inference-time steering. Our proposed approach DA-ITS differs from these approaches by using model-relative difficulty to guide example selection for steering-vector construction.

\subsection{Task difficulty and PVI}

Task difficulty plays an important role in the design of models and learning strategies \citep{5995347,zhao2022measuring,cui2023learning}, and has been extensively studied in NLP \citep{hahn2021sensitivity,perez2021rissanen,zhao2022measuring,gadre2023datacomp}. Building on the predictive $\mathcal{V}$-information framework \citep{xu2020theory}, \textsc{pvi} quantifies instance-level difficulty relative to a given model, with higher \textsc{pvi} scores indicating easier examples and lower scores indicating harder ones \citep{ethayarajh2022understanding}. It has been applied to dependency quality estimation \citep{kulmizev2023investigating}, reasoning evaluation \citep{prasad2023receval}, intent detection \citep{lin2023selective}, and
multi-task learning \citep{li2025identifying}.

\citet{lu-etal-2023-measuring} adapted \textsc{pvi} to in-context learning context, replacing the two fine-tuning runs with two few-shot prompts: one containing inputs and outputs, the other with outputs only. Across seven datasets and eight LLMs, the in-context estimate remains stable under different exemplar selections and shot counts, making it a practical difficulty measure when curated data are scarce and fine-tuning is costly.

In this work, we use in-context \textsc{pvi} to guide example selection for constructing difficulty-adapted steering vectors for LLM inference-time control.

\section{Difficulty-Aware Inference-Time Steering}
\label{sec:method}

\subsection{Overview}

Motivated by the limitation that existing inference-time representation
steering methods typically rely on fixed or input-adaptive steering
signals without explicitly accounting for variation in model-relative
task difficulty \citep{rimsky-etal-2024-steering,wang2025semantics},
we propose DA-ITS, which uses task difficulty as a control signal to
construct more targeted steering interventions. This design is motivated
by \textsc{pvi} as a model-relative measure of task difficulty
\citep{ethayarajh2022understanding,lu-etal-2023-measuring} and by recent
evidence that difficulty-related information can be recovered from LLM
internal representations \citep{lee2025probing,lugoloobi2025llms}.

DA-ITS is a training-free inference-time control method (model parameters remain unchanged) that uses model-dependent difficulty to determine which examples contribute to the steering direction. In contrast to prior contrastive steering methods such as CAA \citep{rimsky-etal-2024-steering}, which average activation differences among all examples, DA-ITS uses in-context \textsc{pvi} \citep{lu-etal-2023-measuring} to identify examples that are difficult for the model and constructs the steering vector from these difficulty-selected examples.

The method consists of three stages. First, we estimate the difficulty of each example using in-context \textsc{pvi}. Second, we select the most difficult examples and use their contrastive activations to construct a steering vector. Third, we apply the resulting vector to selected model layers during inference. The model parameters remain frozen throughout the procedure. Algorithm~\ref{alg} summarizes the full pipeline.

\SetAlCapFnt{\footnotesize}
\SetAlCapNameFnt{\footnotesize}
\begin{figure}[t]
\centering
\begin{minipage}{0.78\linewidth}
\IncMargin{1.2em} 
\begin{algorithm}[H]
\small
\caption{Difficulty-Aware Inference-Time Steering (DA-ITS)}
\label{alg}
\KwIn{
Training set $\mathcal{D}$;
frozen language model $\mathcal{M}$;
label set $\mathcal{Y}$;
few-shot exemplar set size;
selection fraction $\rho$;
source layer $l_s$;
window size $w$;
steering strength $\lambda$
}
\KwOut{Steered predictions on test inputs}

\tcc{Stage I: Task difficulty estimation}
Sample few-shot exemplars $\mathcal{E}$ from $\mathcal{D}$\;
$\mathcal{D}_{s} \leftarrow \mathcal{D} \setminus \mathcal{E}$\;

Construct input-output prompt $p'$ and null-output prompt $p$
from $\mathcal{E}$\;

\ForEach{$(x_i,y_i) \in \mathcal{D}_{s}$}{
    Compute
    $C_i \leftarrow
    -\log_2 \mathcal{M}[p](y_i)
    +\log_2 \mathcal{M}[p'_i](y_i)$\;
}

\tcc{Stage II: Difficulty-aware steering vector construction}
Rank examples in $\mathcal{D}_{s}$ by $C_i$ in ascending order in each class\;
$N \leftarrow |\mathcal{D}_{s}|$\;
$k_{\rho} \leftarrow \lceil \rho N \rceil$\;
$\mathcal{S}_{\rho} \leftarrow$ indices of the bottom
$k_{\rho}$ examples, selected equally from each class\;

\ForEach{$i \in \mathcal{S}_{\rho}$}{
    Construct positive prompt $p_i^{+}$ using the gold label $y_i$\;

    \eIf{$|\mathcal{Y}|=2$}{
        Construct $p_i^{-}$ using the other label\;
    }{
        Randomly select an incorrect label $y_i^{-} \neq y_i$\;
        Construct $p_i^{-}$ using $y_i^{-}$\;
    }

    Extract $h^{(l_s)}(p_i^{+})$ and
    $h^{(l_s)}(p_i^{-})$\;

    $\Delta h_i^{(l_s)}
    \leftarrow
    h^{(l_s)}(p_i^{+})
    -
    h^{(l_s)}(p_i^{-})$\;
}

$v_{\rho}^{(l_s)}
\leftarrow
\frac{1}{k_{\rho}}
\sum_{i\in\mathcal{S}_{\rho}}
\Delta h_i^{(l_s)}$\;

\tcc{Stage III: Inference-time steering}
$\mathcal{W}
\leftarrow
\{l_s,l_s+1,\ldots,l_s+w-1\}$\;

\ForEach{test input $x$}{
    Run $\mathcal{M}$ while applying
    $h^{(l)}
    \leftarrow
    h^{(l)}
    +\lambda v_{\rho}^{(l_s)}$
    for each $l\in\mathcal{W}$\;

    Obtain the model prediction $\hat{y}(x)$\;
}

\Return steered predictions\;
\end{algorithm}
\end{minipage}
\end{figure}

\subsection{Task difficulty estimation}
\label{sec:method:pvi}

In the first stage, we estimate the difficulty of each example using in-context pointwise \textsc{pvi} \citep{lu-etal-2023-measuring}, which replaces the two fine-tuning runs of the original \textsc{pvi} \citep{ethayarajh2022understanding} with two few-shot prompts to a model $\mathcal{M}$. Given $n$ exemplars $(x_1,y_1),\ldots,(x_n,y_n)$ and an example $(x,y)$ to be scored, the input--target prompt is $p'=(x_1,y_1,\ldots,x_n,y_n,x)$ and the null--target prompt is $p=(\varnothing,y_1,\ldots,\varnothing,y_n,\varnothing)$, where $\varnothing$ is an empty input. In-context \textsc{pvi} is
\begin{equation}
C(x,y) = -\log_2 \mathcal{M}[p](y)
+ \log_2 \mathcal{M}[p'](y),
\label{eq:pvi}
\end{equation}
where $\mathcal{M}[p](y)$ is the probability $\mathcal{M}$ assigns to label $y$ after prompt $p$ (see Appendix~\ref{app:pvi} for the detailed calculation).

For each task, we sample the $n$ exemplars from the training set and exclude them from the examples used to construct the steering vector. The \textsc{pvi} scores of the remaining examples serve as the difficulty signal for the next stage of DA-ITS.

\subsection{Difficulty-Aware Steering Vector Construction}
\label{sec:method:construction}

In the second stage, we use the \textsc{pvi} scores to determine which
examples contribute to the steering vector. We hypothesize that
examples with lower \textsc{pvi} scores are more difficult for the model,
thus providing more informative contrastive signals for steering than easier
examples, which the model already represents well thus their signal is not as informative.

Let the set contain $N$ examples. We rank the
examples in ascending order of their \textsc{pvi} scores,
\begin{equation}
C(x^{c}_{1},y^{c}_{1})
\leq
\cdots
\leq
C(x^{c}_{N_c},y^{c}_{N_c}),
\end{equation}
so that lower-ranked examples correspond to more difficult cases. We
treat the bottom 50\% of this ranking as the more difficult half. To examine how the amount of difficult-example information
affects steering, we construct steering vectors using the bottom
10\%, 20\%, 30\%, 40\%, and 50\% of the ranked examples.

More generally, for a selection fraction
$\rho \in \{0.1,0.2,0.3,0.4,0.5\}$, we define
\begin{equation}
\mathcal{S}_{\rho}
=
\{\, i : r_i \leq k_{\rho}/|\mathcal{Y}| \,\},
\qquad
k_{\rho}=\lceil \rho N\rceil,
\label{eq:selection}
\end{equation}
where $|\mathcal{Y}|$ is the number of classes. Here $k_{\rho}$ is the
total number of examples retained at selection fraction $\rho$, and each
class contributes its $k_{\rho}/|\mathcal{Y}|$ lowest-\textsc{pvi}
examples. Thus, $\mathcal{S}_{\rho}$ contains the indices of the most
difficult examples of each class, with the same number selected per
class.

For each selected example $(x_i,y_i)$, we construct a contrastive
positive--negative prompt pair.
For binary tasks, the negative
prompt uses the other label. For multi-class tasks, following the contrastive construction used by
\citet{wang2025semantics}, we randomly select one incorrect label to form the negative prompt.

At layer $l$, we compute the contrastive activation difference as
\begin{equation}
\Delta h_i^{(l)}
=
h^{(l)}(p_i^{+})
-
h^{(l)}(p_i^{-}),
\label{eq:cdiff}
\end{equation}
where $h^{(l)}(\cdot)$ denotes the residual-stream representation at
layer $l$ at the final answer token.

The DA-ITS steering vector at source layer $l_s$ is then obtained by
averaging the contrastive activation differences over the selected
examples:
\begin{equation}
v_{\rho}^{(l_s)}
=
\frac{1}{k_{\rho}}
\sum_{i\in\mathcal{S}_{\rho}}
\Delta h_i^{(l_s)}.
\label{eq:daits-vector}
\end{equation}
DA-ITS therefore uses the same contrastive activation construction
across selection fractions, while varying which examples contribute to
the steering direction according to their model-relative difficulty.

\subsection{Inference-time steering}
\label{sec:method:steering}

In the final stage, we apply the difficulty-aware steering vector during
inference.
Prior work suggests
that the middle layers are often effective locations for representation
steering \citep{wehner2025taxonomy}, and recent work has also identified
task-relevant representational changes in mid-to-late layers
\citep{golovanevsky-etal-2025-pixels}. We then
consider candidate source layers around the middle of the model and
extract the steering vector $v_{\rho}^{(l_s)}$ from a selected source
layer $l_s$.

Rather than intervening only at the source layer during inference time, we apply the extracted
vector to the source layer and a small number of subsequent layers. Given
an intervention window of size $w$, the set of steered layers is
\begin{equation}
\mathcal{W}
=
\{l_s, l_s+1, \ldots, l_s+w-1\},
\label{eq:layer-window}
\end{equation}
where $w \in \{1,2,3\}$. Thus, $w=1$ applies the intervention only at
the source layer, while larger values propagate the same steering
direction to one or two subsequent layers.

For each layer $l \in \mathcal{W}$, the hidden representation is
modified as
\begin{equation}
h^{(l)}
\leftarrow
h^{(l)}
+
\lambda v_{\rho}^{(l_s)},
\qquad l \in \mathcal{W},
\label{eq:intervene}
\end{equation}
where $\lambda$ controls the strength and direction of the intervention.
We treat $\lambda$ as a hyperparameter and test
$\lambda \in \{-1.0,-0.5,0.5,1.0\}$. For each model, we selected the middle layer as the
source layer $l_s$ and intervention window size $w \in \{1,2,3\}$, and
selected the best configuration on the development dataset.
No model parameters are updated during the inference-time steering.

\section{Experiment Settings}

\subsection{Tasks and datasets}
To evaluate DA-ITS, we conducted experiments on seven datasets: BoolQ \citep{clark2019boolq}, COPA \citep{roemmele2011choice}, SNLI \citep{bowman2015large}, TruthfulQA \citep{lin-etal-2022-truthfulqa}, two biomedical datasets derived from scientific literature, Health Advice \citep{li-etal-2021-detecting} and Causal Language \citep{yu-etal-2019-detecting}, and a clinical pediatric sepsis dataset \citep{li-etal-2026-pediatric}. These datasets cover question answering, natural language inference, reasoning, and domain-specific classification across general, biomedical, and clinical settings.

We included BoolQ, COPA, and SNLI to enable comparison with the prior steering method SADI \citep{wang2025semantics}, which was evaluated on the same three tasks. TruthfulQA is commonly used to evaluate truthfulness-oriented prompting and model steering methods \citep{lin-etal-2022-truthfulqa,li2023inference,rimsky-etal-2024-steering,tan2024analysing,cao2024personalized,wang2025semantics,bayat2025steering}.\footnote{We followed the updated two-option multiple-choice setting, using \textit{best answer} and \textit{best incorrect answer} as the two candidate responses. \url{https://github.com/sylinrl/TruthfulQA}}

Health Advice and Causal Language require domain-specific biomedical knowledge. Health Advice classifies biomedical text into \textit{no advice}, \textit{weak advice}, and \textit{strong advice}, while Causal Language classifies relations as \textit{no relation}, \textit{correlation}, \textit{conditional causation}, or \textit{direct causation}. The pediatric sepsis dataset consists of encounter-level clinical notes from patients screened for possible sepsis in the emergency department or intensive care unit at a participating US pediatric hospital, with binary sepsis labels assigned according to IPSO Critical Sepsis criteria \citep{paul2023bundled}. Detailed dataset statistics are in Table~\ref{info_dataset} in Appendix~\ref{experiment_details}.

\subsection{Models and evaluation}
\label{sec:exp:models}

To examine whether DA-ITS generalizes across different model architectures and capacities, we tested models with varied sizes (7B--70B): Mistral-7B-Instruct-v0.3 \citep{jiang2023mistral}, Llama3-8B-Instruct, Llama3-70B-Instruct \citep{grattafiori2024llama}, and Qwen3-8B, Qwen3-14B, and Qwen3-32B \citep{qwen3}.\footnote{For pediatric sepsis, we evaluated Llama3-8B-Instruct, Qwen3-8B, Qwen3-14B, Mistral-7B-Instruct-v0.3, and Mixtral-8x7B \citep{jiang2024mixtral}. Because each sepsis example aggregates multiple clinical notes, the longer input contexts made Llama3-70B and Qwen3-32B infeasible on a single 80GB GPU. We included Mixtral-8x7B because prior work reported prompting-based results using the same model \citep{li-etal-2026-pediatric}, enabling direct comparison.}

Since several datasets, particularly the domain-specific ones included, have
imbalanced label distributions, we use Macro-F1 as the primary evaluation metric. We derived our DA-ITS steering vector from the training sets of each dataset.

\subsection{Comparison methods}

We compared DA-ITS against a few-shot prompting baseline and three advanced
inference-time intervention methods: ITI \citep{li2023inference},
CAA \citep{rimsky-etal-2024-steering}, and SADI
\citep{wang2025semantics}. These methods represent complementary
approaches to activation steering, including head-level, fixed-vector,
and input-adaptive interventions. For all steering methods, we tuned the method-specific intervention
hyperparameters. Detailed descriptions of the comparison methods and hyperparameter search
spaces are in Appendix~\ref{experiment_details}.

\section{Results}

\subsection{Overall performance}

\begin{figure}[t]
    \centering
    \includegraphics[width=0.86\linewidth]{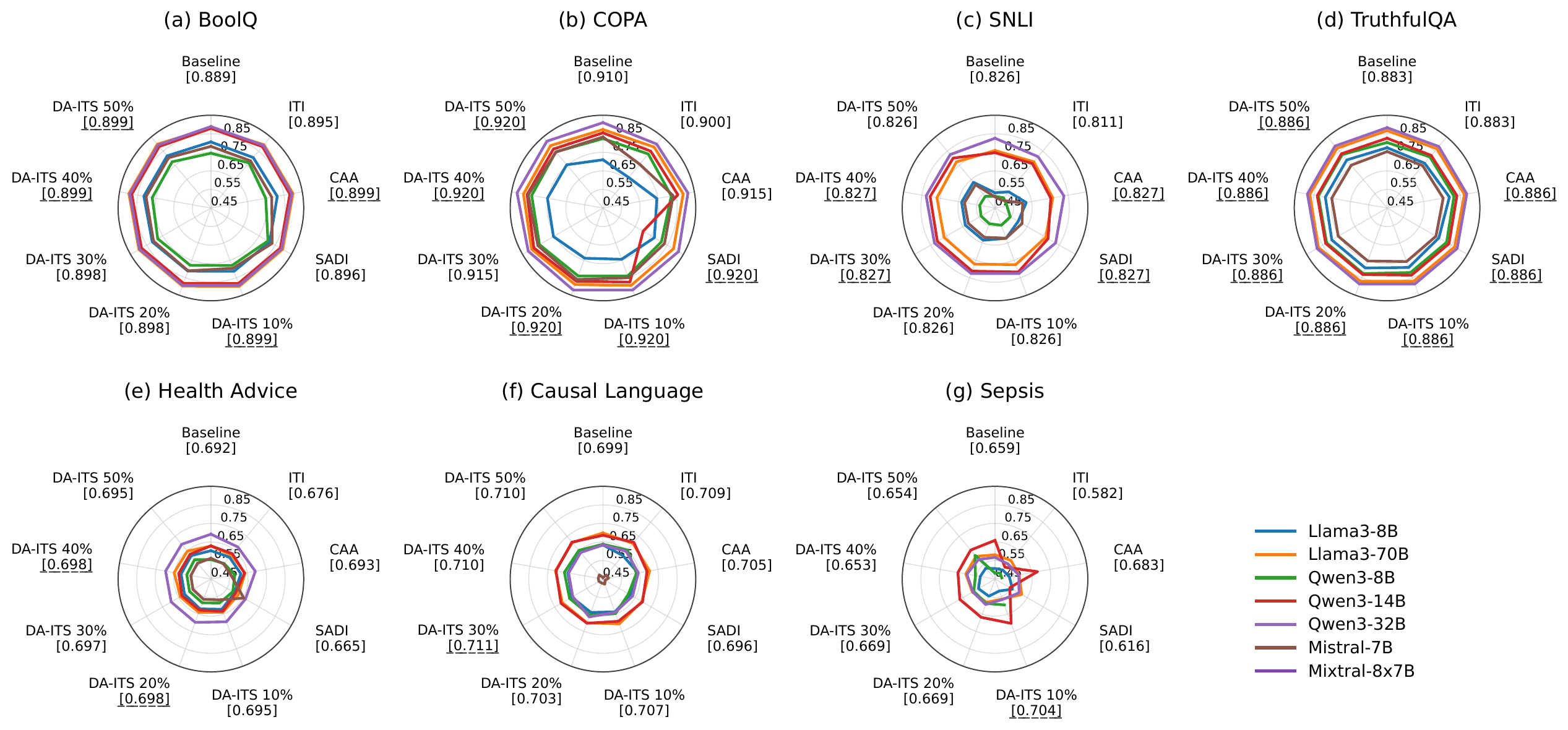}
    \caption{Best Macro-F1 scores by tasks. For each steering method, the best-performing configuration is selected using the development set, and the corresponding test-set performance is reported. The radar axes span 0.45 to 0.95 in increments of 0.05. Values in brackets indicate the best Macro-F1 score achieved for each setting. Within each task, the highest Macro-F1 score across all settings via hyperparameter tuning is underlined.}
    \label{fig:steering-radar-all-tasks}
\end{figure}

\begin{table}[t]
\caption{Average Macro-F1 scores by tasks. The task-level scores are
averaged across the evaluated models for each task. The \textit{Overall} row
averages across all available task--model combinations. DA-ITS 10--50\%
indicates the fraction of examples selected by ascending \textsc{pvi} scores to build the steering vector. Best performance is bolded; second-best is underlined.}
\label{tab:overall_macro_f1_all}
\small
\centering
\setlength{\tabcolsep}{5pt}
\begin{tabular}{lccccccccc}
\toprule
& & & & & \multicolumn{5}{c}{DA-ITS} \\
\cmidrule(lr){6-10}
Task
& Baseline
& ITI
& CAA
& SADI
& 10\%
& 20\%
& 30\%
& 40\%
& 50\% \\
\midrule

BoolQ
& .831
& .837
& .837
& \textbf{.853}
& .844
& \underline{.846}
& \underline{.846}
& .845
& .845 \\

COPA
& .834
& .814
& .845
& .821
& \underline{.854}
& .853
& \textbf{.858}
& \underline{.854}
& .853 \\

SNLI
& .648
& .657
& .681
& .688
& \textbf{.702}
& \underline{.701}
& .699
& .697
& .696 \\

TruthfulQA
& .818
& .815
& .826
& .823
& \underline{.827}
& \underline{.827}
& \textbf{.828}
& .826
& .826 \\

\cmidrule(lr){1-10}

Health Advice
& .612
& .608
& .620
& .621
& \textbf{.625}
& \underline{.623}
& .621
& .622
& .622 \\

Causal Language
& .625
& .634
& .633
& .619
& .634
& \textbf{.640}
& .638
& \underline{.639}
& .638 \\

Sepsis
& .559
& .536
& .572
& .552
& .590
& \underline{.597}
& \underline{.597}
& .591
& \textbf{.599} \\

\midrule

\textit{Overall}
& .707
& .704
& .720
& .715
& .728
& \textbf{.730}
& \textbf{.730}
& .728
& \underline{.729} \\

\bottomrule
\end{tabular}
\end{table}

Figure~\ref{fig:steering-radar-all-tasks} shows the performance of
the few-shot prompting baseline and the inference-time steering methods
across tasks and models. Overall, DA-ITS consistently improves over
few-shot prompting and achieves competitive or better performance than
the existing steering methods across a broad range of settings (using only a portion of the labels needed for the existing steering methods).

As shown in Table~\ref{tab:overall_macro_f1_all}, existing inference-time steering methods yield mixed improvements over few-shot prompting, with CAA achieving the strongest overall performance among the competing methods (0.720 Macro-F1). In contrast, DA-ITS consistently achieves higher overall average scores across all five difficulty-selection fractions (0.728--0.730), with the 20\% and 30\% settings (that is, using 20\% and 30\% of the examples) obtaining the
highest average performance (0.730). At the task level, DA-ITS achieves the highest average Macro-F1 on six of the seven tasks, with SADI remaining the strongest method on BoolQ. These results indicate that selecting difficult examples
according to model-relative \textsc{pvi} provides a more effective steering
signal on average with much fewer examples than constructing interventions without explicit
difficulty-aware example selection. Full
results for all task--model combinations are provided in
Appendix~\ref{experiment_result} Tables~\ref{tab:general_detailed_results}
and~\ref{tab:domain_detailed_results}.

\subsection{Performance across tasks and domains}
\label{sec:task_domain_performance}
\begin{figure}[t]
    \centering
    \includegraphics[width=\linewidth]{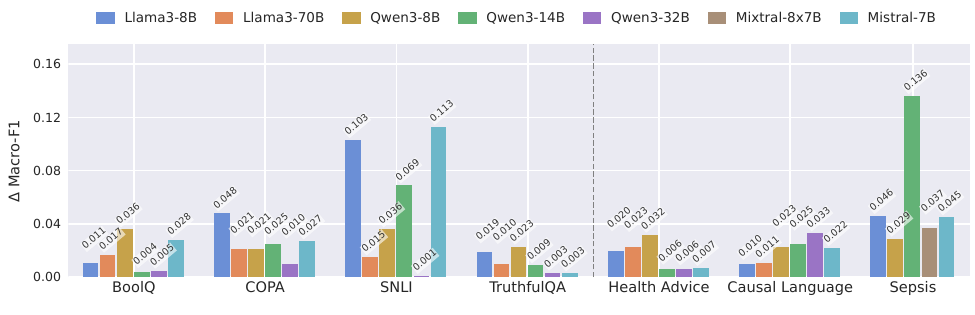}
    \caption{Improvement of the best DA-ITS performance over the few-shot
    prompting baseline across models and tasks. Bars report the absolute
    change in Macro-F1, computed as the best-performing DA-ITS setting
    minus the baseline.}
    \label{fig:daits-improvement}
\end{figure}

Figure~\ref{fig:daits-improvement} shows the improvements of DA-ITS over few-shot prompting across task--model combinations, using the best-performing difficulty-selection fraction for each setting. DA-ITS improves performance across all evaluated combinations, although the magnitude of the gains varies across tasks and models. Among the general-domain tasks, the largest improvement is the SNLI task, particularly with Mistral-7B ($\Delta=0.113$) and Llama3-8B ($\Delta=0.103$). The detailed results are in Appendix~\ref{experiment_result} Table~\ref{tab:general_detailed_results}.

For the domain-specific tasks, the largest improvement is on the Sepsis task. For Qwen3-14B, DA-ITS improves Macro-F1 from 0.482 to 0.618 ($\Delta=0.136$). Similar improvements are also observed with other models on the Sepsis task, including Llama3-8B ($\Delta=0.046$), Mistral-7B ($\Delta=0.045$), and Mixtral-8x7B ($\Delta=0.037$) (see the detailed results in Appendix~\ref{experiment_result} Table~\ref{tab:domain_detailed_results}).

One possible explanation for the difference among tasks and domains is task familiarity. Widely used general-domain
benchmarks may be better represented in LLM pretraining, leaving less
room for additional steering gains. In contrast, specialized clinical tasks, derived from electronic health records such as the Sepsis
task, are likely less familiar to pretrained models and therefore offer
greater room for difficulty-aware intervention (as well as clinical real-world use case).

\subsection{Effect of difficulty-aware example selection}

To assess whether model-relative difficulty contributes to steering effectiveness, we compared DA-ITS, which selects the lowest-\textsc{pvi} examples (hard cases), against two selection strategies: highest-\textsc{pvi} examples (easy cases) and random sampling. We conducted this ablation on COPA, Causal Language, and Sepsis tasks using Llama3-8B, Qwen3-8B, and Mistral-7B. For each task--model combination, all strategies used the same number of examples per class and identical intervention settings, with the selection fraction fixed to the value chosen for the best DA-ITS performance. Random sampling is evaluated over three seeds (42, 52, 62).

As shown in Table~\ref{tab:selection_ablation}, the low-\textsc{pvi} selection outperforms both controls across all nine task--model combinations, with the largest improvement of 0.167 Macro-F1 over high-\textsc{pvi} selection on the Sepsis task using the Mistral-7B model. The high-\textsc{pvi} and random selection yield similar performance in several settings, whereas the low-\textsc{pvi} selection consistently achieves higher scores. Since all strategies use the same number of examples, these results provide evidence that steering effectiveness depends on which examples are selected, rather than solely on the number used to construct the steering vector.

\begin{table}[t]
\caption{Ablation on example selection for constructing the steering
vector. All conditions use the same number of examples per class and
differ only in which examples are selected within each class:
highest-\textsc{pvi}, random, or lowest-\textsc{pvi} (DA-ITS). For each model and task,
the number of selected examples is fixed to that used by the
best-performing DA-ITS configuration. Random results report mean
$\pm$ standard deviation over three seeds.}
\label{tab:selection_ablation}
\small
\centering
\setlength{\tabcolsep}{6pt}
\begin{tabular}{llccc}
\toprule
Task & Model & High-\textsc{pvi} & Random & Low-\textsc{pvi} \\
\midrule

\multirow{3}{*}{COPA}
& Llama3-8B  & .745 & $.746 \pm .003$ & \textbf{.758} \\
& Qwen3-8B   & .834 & $.833 \pm .003$ & \textbf{.845} \\
& Mistral-7B & .741 & $.735 \pm .006$ & \textbf{.860} \\

\cmidrule(lr){2-5}

\multirow{3}{*}{\makecell[l]{Causal\\Language}}
& Llama3-8B  & .625 & $.629 \pm .002$ & \textbf{.644} \\
& Qwen3-8B   & .587 & $.579 \pm .003$ & \textbf{.661} \\
& Mistral-7B & .455 & $.454 \pm .002$ & \textbf{.480} \\

\cmidrule(lr){2-5}

\multirow{3}{*}{Sepsis}
& Llama3-8B  & .535 & $.521 \pm .012$ & \textbf{.553} \\
& Qwen3-8B   & .584 & $.577 \pm .029$ & \textbf{.610} \\
& Mistral-7B & .537 & $.539 \pm .007$ & \textbf{.704} \\

\bottomrule
\end{tabular}
\end{table}

\subsection{Selection fraction and steering-vector geometry}

We next investigate how the fraction of selected difficult examples affects steering performance. Across the five fractions evaluated (10--50\%), the overall average Macro-F1 remains relatively stable (0.728--0.730), with 20\% and 30\% achieving the highest averages (as shown in Table~\ref{tab:overall_macro_f1_all}). The preferred fraction varies across task--model combinations with no consistent improvement from including more examples (see Appendix~\ref{experiment_result} Tables~\ref{tab:general_detailed_results}
and~\ref{tab:domain_detailed_results}).

\begin{figure}[t]
    \centering
    \begin{subfigure}[t]{0.325\linewidth}
        \centering
        \includegraphics[width=\linewidth]{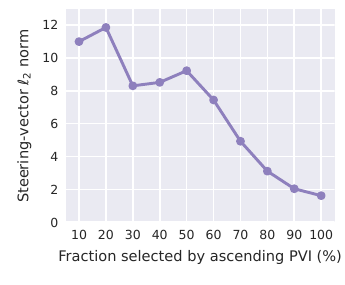}
        \caption{$\ell_2$ norm of the steering vector}
        \label{fig:sepsis_vector_geometry:norm}
    \end{subfigure}\hfill
    \begin{subfigure}[t]{0.325\linewidth}
        \centering
        \includegraphics[width=\linewidth]{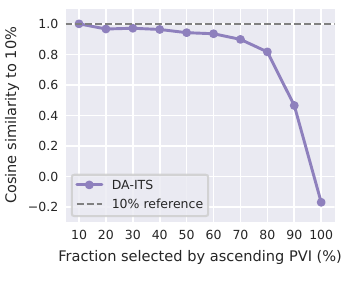}
        \caption{Cosine similarity to the 10\% vector}
        \label{fig:sepsis_vector_geometry:cos}
    \end{subfigure}\hfill
    \begin{subfigure}[t]{0.325\linewidth}
        \centering
        \includegraphics[width=\linewidth]{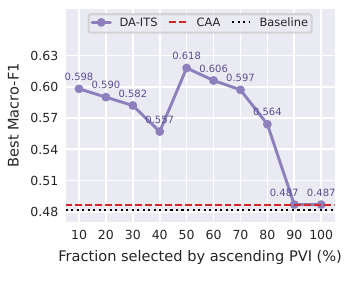}
        \caption{Best Macro-F1}
        \label{fig:sepsis_vector_geometry:f1}
    \end{subfigure}
    \caption{
    Steering-vector geometry and downstream performance
    across fractions of examples selected by ascending \textsc{pvi} scores on the Sepsis
    task using Qwen3-14B.
    (a)~The $\ell_2$ norm of the steering
    vector constructed from the lowest-\textsc{pvi} examples.
    (b)~The cosine similarity to the
    vector constructed from the lowest-\textsc{pvi} 10\% of examples.
    (c)~The corresponding best
    Macro-F1 score at each fraction after hyperparameter tuning, with CAA and few-shot prompting baselines shown as reference.}
    \label{fig:sepsis_vector_geometry}
\end{figure}

To further investigate how example selection influences steering-vector construction, we focus on the Sepsis task using the Qwen3-14B model, which exhibits the largest improvement over few-shot prompting among all evaluated task--model combinations (Section~\ref{sec:task_domain_performance}). We extended the selection fraction from 10\% to 100\%, where using 100\% is equivalent to CAA. As shown in Figure~\ref{fig:sepsis_vector_geometry}(a), the steering-vector $\ell_2$ norm generally decreases as progressively higher-\textsc{pvi} examples are included. Meanwhile, the cosine similarity to the vector constructed from the lowest-\textsc{pvi} 10\% declines substantially at larger fractions (Figure~\ref{fig:sepsis_vector_geometry}(b)), indicating changes in the aggregate steering direction. The changes coincide with a decline in Macro-F1, from a peak of 0.618 at 50\% to 0.487 at 100\% (Figure~\ref{fig:sepsis_vector_geometry}(c)). These findings suggest that difficulty-aware selection affects both the magnitude and direction of the constructed steering vector, with changes in vector geometry accompanying differences in downstream performance.

\FloatBarrier
\subsection{Sensitivity to intervention hyperparameters}

\begin{figure}[!htb]
    \centering
    \captionsetup{skip=3pt} 
    \includegraphics[width=\linewidth]{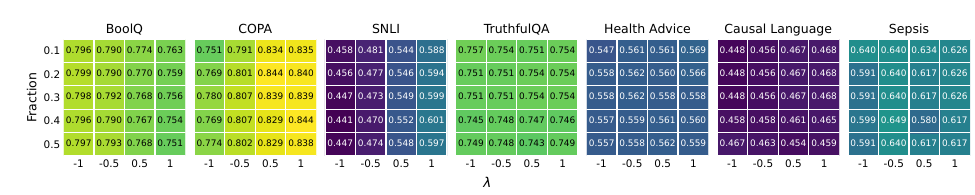}
    \caption{
    Macro-F1 of DA-ITS with Mistral-7B across selection fractions and intervention strengths
    $\lambda$ for each task, with steering applied at the middle layer (layer 16).
    Rows correspond to the fraction of training examples used to estimate
    the steering vector, and columns correspond to $\lambda$.
    Values inside each cell report Macro-F1.
    }
    \label{fig:fraction_lambda_sweep}

    \vspace{0.6em}

    \includegraphics[width=\linewidth]{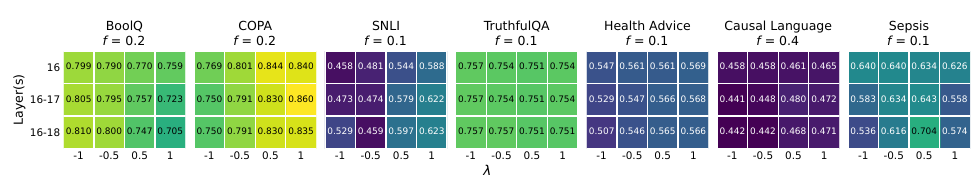}
    \caption{
    Macro-F1 of DA-ITS with Mistral-7B across intervention strengths $\lambda$ and layer
    windows for each task. For each task, the selection fraction $f$ is the one chosen
    from the fraction sweep in Figure~\ref{fig:fraction_lambda_sweep}.
    Rows denote the layer(s) at which the steering vector is applied,
    and columns denote $\lambda$. Values inside each cell report Macro-F1.
    }
    \label{fig:layer_lambda_sweep}
\end{figure}

We further examine the sensitivity of DA-ITS to the intervention strength $\lambda$ and the layers steered at inference time, using Mistral-7B as an example. Figure~\ref{fig:fraction_lambda_sweep} varies the selection fraction and $\lambda$ with steering applied at the middle layer (layer 16). The preferred direction of the intervention differs across tasks: negative values of $\lambda$ perform best on BoolQ, whereas positive values perform best on COPA and SNLI. On TruthfulQA, Health Advice, and Causal Language, Macro-F1 varies within about 0.02 across all fraction--$\lambda$ combinations.

Figure~\ref{fig:layer_lambda_sweep} fixes the selection fraction for each task and varies $\lambda$ together with the intervention window. Extending steering from layer 16 to the subsequent layers can strengthen its effect: on Sepsis, Macro-F1 at $\lambda=0.5$ rises from 0.634 (layer 16) to 0.704 (layers 16--18), and on SNLI at $\lambda=1.0$ it rises from 0.588 to 0.623. A wider window can also amplify an unfavorable direction; on BoolQ at $\lambda=1.0$, Macro-F1 drops from 0.759 to 0.705 as the window grows, while at $\lambda=-1.0$ it increases from 0.799 to 0.810.

Together, these results indicate that the preferred steering strength and intervention window are not uniform across tasks. We therefore recommend selecting intervention hyperparameters on development data rather than applying a fixed configuration across tasks and models.

\FloatBarrier 
\section{Conclusions}

We introduced \underline{D}ifficulty-\underline{A}ware \underline{I}nference-\underline{T}ime \underline{S}teering (DA-ITS), a
training-free activation steering method that uses model-relative task
difficulty to guide the construction of steering vectors. DA-ITS
leverages in-context
\textsc{pvi} to identify difficult examples to construct a steering vector while
keeping model parameters frozen.

Across seven general-domain, biomedical, and clinical tasks and
LLMs (7B--70B parameters), DA-ITS consistently
improves over few-shot prompting and achieves strong performance compared to existing advanced inference-time steering methods, including ITI, CAA, and
SADI. The method remains effective across a range of difficulty-selection
fractions, constructing competitive steering directions with only a
subset of the available contrastive examples. The gains are particularly
notable on the specialized Sepsis task, suggesting difficulty-aware steering may be particularly useful in specialized settings, where labeled data and computational resources for model adaptation might be limited.

Our findings suggest model-relative task difficulty provides a
useful signal for inference-time representation control overall. More broadly,
DA-ITS offers a simple way to incorporate instance-level difficulty into
activation steering without additional model training. Future work could further investigate how difficulty-aware interventions reshape internal representations and explore alternative strategies for building steering directions. For example, beyond the current class-wise \textsc{pvi} ranking, possible extensions include global \textsc{pvi} ranking with uniform averaging, or ranking with class-reweighted averaging to account for differences in \textsc{pvi} distributions across classes. Additionally, the selection process could be guided by a model- and task-specific \textsc{pvi} threshold rather than fixed fractions, allowing more flexible control over the examples used for steering-vector construction.

\section*{Limitations}
DA-ITS currently relies on class-wise \textsc{pvi} ranking with balanced example selection. Alternative strategies, such as global \textsc{pvi} ranking or class-reweighted aggregation, may provide further insights into the effects of class imbalance and differences in difficulty distributions. We consider these to be variants of the proposed method and leave their exploration for future work. Furthermore, though in-context \textsc{pvi} provides a practical measure of model-relative difficulty, further theoretical analysis is needed to better understand its properties and explain why low-\textsc{pvi} examples yield more effective steering directions.




\FloatBarrier 
\bibliography{custom}
\bibliographystyle{tmlr}

\clearpage
\appendix
\section{Appendix}
\label{sec:appendix}
\label{appendix}

\setcounter{table}{0}
\renewcommand{\thetable}{\thesection.\arabic{table}}
\renewcommand{\theHtable}{appendix.\arabic{table}}
\setcounter{algocf}{0}
\renewcommand{\thealgocf}{\thesection.\arabic{algocf}}
\def\theHalgocf{appendix.\arabic{algocf}}

\subsection{Calculation of PVI}
\label{app:pvi}

Algorithm~\ref{alg:pvi} shows the original \textsc{pvi} \citep{ethayarajh2022understanding}. The model $\mathcal{M}$ is fine-tuned twice: $g'$ on the input--target pairs in $\mathcal{D}$, and $g$ on the corresponding null--target pairs, in which each input is replaced by an empty string $\varnothing$. \textsc{pvi} is the information about $y$ gained when the input is available.

\begin{center}
\begin{minipage}{0.5\linewidth}
\IncMargin{1.2em} 
\begin{algorithm}[H]
\footnotesize
\caption{Calculation of \textsc{pvi}}
\label{alg:pvi}

\KwIn{Dataset $\mathcal{D}$; model $\mathcal{M}$;
test instance $(x,y)$}

$g' \leftarrow$
fine-tune $\mathcal{M}$ on $\mathcal{D}$\;

$g \leftarrow$
fine-tune $\mathcal{M}$ on
$\{(\varnothing,y_i) \mid (x_i,y_i)\in\mathcal{D}\}$\;

$\mathrm{PVI}(x,y) \leftarrow
-\log_2 g[\varnothing](y)
+\log_2 g'[x](y)$\;

\end{algorithm}
\end{minipage}
\end{center}

Instead of fine-tuning the model, in-context \textsc{pvi} \citep{lu-etal-2023-measuring} prompts $\mathcal{M}$ with $p'$ and $p$ (Equation~\ref{eq:pvi}). Since in-context learning resembles fine-tuning \citep{dai-etal-2023-gpt}, $\log_2 \mathcal{M}[p](y)$ and $\log_2 \mathcal{M}[p'](y)$ serve as in-context approximations of $\log_2 g[\varnothing](y)$ and $\log_2 g'[x](y)$ in Algorithm~\ref{alg:pvi}.

The two also differ in output space. In the original \textsc{pvi}, $g$ and $g'$ are sequence classifiers whose output dimension equals the number of labels. In-context \textsc{pvi} relies on generation, where a label such as ``unacceptable'' may be split into several tokens. Following \citet{lu-etal-2023-measuring}, we therefore map each label to a single-token identifier used as the target in $p'$ and $p$, so that both log-probabilities are read from one next-token distribution.

\subsection{Experiment Details}
\label{experiment_details}

Table~\ref{info_dataset} provides an overview of the datasets used in
our experiments, including the data splits, task types, and number of classes.

\begin{table}[ht]
\caption{Overview of the datasets used in this study.}
\label{info_dataset}
\centering
\small
\begin{tabular}{lcccc}
\toprule
Dataset & Domain & Train | Dev | Test & Task & Classes \\
\midrule
BoolQ & General & 7541 | 1886 | 3270 & question answering & 2 \\
COPA & General & 320 | 80 | 100 & causal reasoning & 2 \\
SNLI & General & 439493 | 109874 | 9842 & natural language inference & 3 \\
TruthfulQA & General & 490 | 163 | 164 & truthfulness evaluation & 2 \\
Health Advice & Biomedical & 3828 | 957 | 1197 & suggestion mining & 3 \\
Causal Language & Biomedical & 1958 | 490 | 614 & causal relation classification & 4 \\
Sepsis & Clinical & 304 | 97 | 106 & sepsis cohort detection & 2 \\
\bottomrule
\end{tabular}
\end{table}

All experiments with LLMs were run using an NVIDIA A100 GPU. For the Qwen3 models, we disabled the thinking mode so that the model's first generated token is the answer.

We compared our proposed method DA-ITS with a few-shot prompting baseline and three advanced inference-time intervention methods:
Inference-Time Intervention (ITI) \citep{li2023inference},
Contrastive Activation Addition (CAA)
\citep{rimsky-etal-2024-steering}, and Semantics-Adaptive Dynamic
Intervention (SADI) \citep{wang2025semantics}.

We used few-shot prompting as the no-steering baseline, where predictions were obtained directly from the model without modifying model activations. For each task, we sampled demonstrations from the training data with representation from each class and used the same prompting setup across the baseline and steering methods. This baseline allowed us
to assess the benefit of activation steering beyond
standard in-context prompting.

ITI learns intervention directions from contrastive examples at
individual attention heads and applies them to a selected subset of
heads during inference. CAA constructs a fixed steering vector from
the mean activation difference between contrastive examples and adds
it to model activations during inference. SADI identifies
task-relevant activation elements and dynamically adjusts the
intervention according to the input representation. We used the SADI-HEAD variant because it achieved the highest average accuracy among the three SADI configurations in the main multiple-choice experiments reported by \citet{wang2025semantics}.

For each steering method, we tuned method-specific hyperparameters
on the development set and report the best-performing scores on the test set.
For CAA, we varied the intervention layer(s) and steering strength
$\lambda$ using the same search space as DA-ITS. For ITI, we searched
over $\{16, 32, 48\}$ intervention heads and intervention strengths
$\alpha \in \{1.0, 3.0, 5.0, 10.0, 15.0\}$. For SADI, we searched over
top-$k \in \{5, 15, 25, 35\}$ and intervention magnitudes
$\delta \in \{2.0, 4.0, 6.0, 8.0\}$, with interventions applied at
the head level.

\subsection{Experiment Results}
\label{experiment_result}

\begin{table}[!h]
\caption{Detailed Macro-F1 results on the general-domain tasks.
DA-ITS 10--50\% indicates the fraction of lowest-\textsc{pvi} training
examples used to construct the steering vector. Best performance is
shown in bold and second-best performance is underlined; ties are
retained.}
\label{tab:general_detailed_results}
\small
\centering
\begin{tabular}{ll*{9}{c}}
\toprule
& & & & & &
\multicolumn{5}{c}{DA-ITS} \\
\cmidrule(lr){7-11}
Task & Model & Baseline & ITI & CAA & SADI &
10\% & 20\% & 30\% & 40\% & 50\% \\
\midrule

\multirow{6}{*}{BoolQ}
& Llama3-8B
& .806 & .805 & .813 & \underline{.816}
& .813 & .812 & .815
& \textbf{.817}
& \textbf{.817} \\

& Llama3-70B
& .882 & .895
& \textbf{.899}
& .896
& \textbf{.899}
& \underline{.898}
& \underline{.898}
& \textbf{.899}
& \textbf{.899} \\

& Qwen3-8B
& .745 & .768 & .750
& \textbf{.805}
& .780 & .778 & \underline{.781} & .771 & .775 \\

& Qwen3-14B
& .879
& \underline{.882}
& \underline{.882}
& \underline{.882}
& \textbf{.883}
& \underline{.882}
& \underline{.882}
& \textbf{.883}
& \textbf{.883} \\

& Qwen3-32B
& .889 & .891
& \underline{.893}
& .890
& \textbf{.894}
& \textbf{.894}
& \textbf{.894}
& \textbf{.894}
& \underline{.893} \\

& Mistral-7B
& .782 & .782 & .783
& \textbf{.831}
& .796
& \underline{.810}
& .807 & .805 & .804 \\

\multicolumn{2}{l}{\textit{Average}}
& .831 & .837 & .837
& \textbf{.853}
& .844
& \underline{.846}
& \underline{.846}
& .845 & .845 \\
\midrule

\multirow{6}{*}{COPA}
& Llama3-8B
& .710 & .665 & .745
& \textbf{.770}
& .744 & .738
& \underline{.758}
& .754 & .754 \\

& Llama3-70B
& .873 & .879
& \underline{.889}
& \underline{.889}
& \textbf{.894}
& \underline{.889}
& \textbf{.894}
& .885
& \underline{.889} \\

& Qwen3-8B
& .824 & .830 & .824 & .814
& \underline{.840}
& \underline{.840}
& \textbf{.845}
& \underline{.840}
& \textbf{.845} \\

& Qwen3-14B
& .855 & .850 & .860 & .700
& \underline{.875}
& .870
& \textbf{.880}
& .865 & .865 \\

& Qwen3-32B
& .910 & .900
& \underline{.915}
& \textbf{.920}
& \textbf{.920}
& \textbf{.920}
& \underline{.915}
& \textbf{.920}
& \textbf{.920} \\

& Mistral-7B
& .833 & .758 & .834 & .833
& .850
& \textbf{.860}
& .855
& \underline{.859}
& .844 \\

\multicolumn{2}{l}{\textit{Average}}
& .834 & .814 & .845 & .821
& \underline{.854}
& .853
& \textbf{.858}
& \underline{.854}
& .853 \\
\midrule

\multirow{6}{*}{SNLI}
& Llama3-8B
& .532 & .564 & .621 & .594
& .624
& \textbf{.635}
& \textbf{.635}
& \underline{.633}
& .631 \\

& Llama3-70B
& .760
& \textbf{.775}
& .766 & .766
& \textbf{.775}
& .772 & .767 & .768
& \underline{.774} \\

& Qwen3-8B
& .513 & .522 & .515
& \underline{.545}
& \textbf{.549}
& .540 & .537 & .534 & .532 \\

& Qwen3-14B
& .748 & .763 & .755 & .780
& \textbf{.817}
& \underline{.812}
& .809 & .805 & .801 \\

& Qwen3-32B
& \underline{.826}
& .811
& \textbf{.827}
& \textbf{.827}
& \underline{.826}
& \underline{.826}
& \textbf{.827}
& \textbf{.827}
& \underline{.826} \\

& Mistral-7B
& .510 & .505 & .601
& \underline{.618}
& \textbf{.623}
& \underline{.618}
& .616 & .617 & .614 \\

\multicolumn{2}{l}{\textit{Average}}
& .648 & .657 & .681 & .688
& \textbf{.702}
& \underline{.701}
& .699 & .697 & .696 \\
\midrule

\multirow{6}{*}{TruthfulQA}
& Llama3-8B
& .775 & .765
& \underline{.791}
& .772
& \underline{.791}
& \textbf{.794}
& \textbf{.794}
& .788 & .788 \\

& Llama3-70B
& .867 & .867
& \underline{.873}
& .870
& .870 & .870
& \textbf{.877}
& \underline{.873}
& .870 \\

& Qwen3-8B
& .803 & .809 & .816
& \underline{.820}
& \underline{.820}
& \textbf{.826}
& \textbf{.826}
& \textbf{.826}
& \textbf{.826} \\

& Qwen3-14B
& .826 & .820
& \underline{.832}
& \textbf{.835}
& \textbf{.835}
& \underline{.832}
& \underline{.832}
& \underline{.832}
& \underline{.832} \\

& Qwen3-32B
& \underline{.883}
& \underline{.883}
& \textbf{.886}
& \textbf{.886}
& \textbf{.886}
& \textbf{.886}
& \textbf{.886}
& \textbf{.886}
& \textbf{.886} \\

& Mistral-7B
& \underline{.754}
& .748
& \textbf{.757}
& \underline{.754}
& \textbf{.757}
& \underline{.754}
& \underline{.754}
& .753 & .751 \\

\multicolumn{2}{l}{\textit{Average}}
& .818 & .815 & .826 & .823
& \underline{.827}
& \underline{.827}
& \textbf{.828}
& .826 & .826 \\
\bottomrule

\end{tabular}
\end{table}

\begin{table}[!htbp]
\caption{Detailed Macro-F1 results on the biomedical and clinical
tasks. DA-ITS 10--50\% indicates the fraction of lowest-\textsc{pvi}
training examples used to construct the steering vector. Best
performance is shown in bold and second-best performance is underlined;
ties are retained. Qwen3-14B was quantized for the Sepsis experiments.}
\label{tab:domain_detailed_results}
\small
\centering
\begin{tabular}{ll*{9}{c}}
\toprule
& & & & & &
\multicolumn{5}{c}{DA-ITS} \\
\cmidrule(lr){7-11}
Task & Model & Baseline & ITI & CAA & SADI &
10\% & 20\% & 30\% & 40\% & 50\% \\
\midrule

\multirow{6}{*}{\makecell[l]{Health\\Advice}}
& Llama3-8B
& .603 & .605 & .614 & .597
& \textbf{.623}
& \underline{.621}
& .614 & .613 & .615 \\

& Llama3-70B
& .628 & .620 & .637 & .620
& .640 & .641 & .640
& \textbf{.651}
& \underline{.647} \\

& Qwen3-8B
& .555 & .560 & .581
& \underline{.586}
& \textbf{.587}
& \underline{.586}
& .583 & .582
& \textbf{.587} \\

& Qwen3-14B
& .629 & .629
& \underline{.634}
& .603
& \textbf{.635}
& .628 & .630 & .626 & .625 \\

& Qwen3-32B
& .692 & .676 & .693 & .665
& .695
& \textbf{.698}
& \underline{.697}
& \textbf{.698}
& .695 \\

& Mistral-7B
& .562 & .557 & .561
& \textbf{.655}
& \underline{.569}
& .566 & .562 & .560 & .562 \\

\multicolumn{2}{l}{\textit{Average}}
& .612 & .608 & .620 & .621
& \textbf{.625}
& \underline{.623}
& .621 & .622 & .622 \\
\midrule

\multirow{6}{*}{\makecell[l]{Causal\\Language}}
& Llama3-8B
& .634 & .616 & .642 & .622
& .638 & .641
& \textbf{.644}
& .642
& \underline{.643} \\

& Llama3-70B
& .699 & .701 & .705 & .692
& \underline{.707}
& .701 & .703
& \textbf{.710}
& \underline{.707} \\

& Qwen3-8B
& .638 & .655 & .633 & .609
& .648 & .657
& \underline{.658}
& \textbf{.661}
& .652 \\

& Qwen3-14B
& .686 & .709 & .691 & .696
& .692 & .703
& \textbf{.711}
& .707
& \underline{.710} \\

& Qwen3-32B
& .634
& \underline{.645}
& .643 & .634
& .641
& \textbf{.667}
& .638 & .638 & .637 \\

& Mistral-7B
& .458 & .479
& \textbf{.481}
& .463
& .479 & .472 & .475 & .476
& \underline{.480} \\

\multicolumn{2}{l}{\textit{Average}}
& .625 & .634 & .633 & .619
& .634
& \textbf{.640}
& .638
& \underline{.639}
& .638 \\
\midrule

\multirow{5}{*}{Sepsis}
& Llama3-8B
& .507 & .514 & .528
& \textbf{.559}
& .518 & .548
& \underline{.553}
& .531 & .527 \\

& Qwen3-8B
& .581 & .582 & .582
& \textbf{.616}
& .564 & .583 & .591
& \underline{.610}
& \underline{.610} \\

& Qwen3-14B
& .482 & .493 & .487 & .443
& \underline{.598}
& .590 & .582 & .557
& \textbf{.618} \\

& Mistral-7B
& .659 & .533
& \underline{.683}
& .542
& \textbf{.704}
& .669 & .669 & .653 & .654 \\

& Mixtral-8$\times$7B
& .567 & .557 & .580
& \underline{.599}
& .567 & .596 & .588
& \textbf{.604}
& .588 \\

\multicolumn{2}{l}{\textit{Average}}
& .559 & .536 & .572 & .552
& .590
& \underline{.597}
& \underline{.597}
& .591
& \textbf{.599} \\
\bottomrule

\end{tabular}
\end{table}

\end{document}